\documentclass[11pt]{article}

\usepackage{acl}

\usepackage{times}
\usepackage{latexsym}
\usepackage[T1]{fontenc}
\usepackage[utf8]{inputenc}
\usepackage{microtype}
\usepackage{subcaption}
\usepackage{booktabs}

\usepackage{inconsolata}
\usepackage{kotex}

\usepackage{booktabs}
\usepackage{multirow}
\usepackage{array}

\usepackage[section]{placeins}

\usepackage{graphicx}
\usepackage{titlesec}
\usepackage{caption}
\usepackage{xcolor}
\usepackage{framed}
\definecolor{shadecolor}{gray}{0.95}

\newcommand\blfootnote[1]{%
  \begingroup
  \renewcommand\thefootnote{}\footnote{#1}%
  \addtocounter{footnote}{-1}%
  \endgroup
}
\newcolumntype{C}{>{\footnotesize}c}

\title{OGen: Ontology-Grounded Generative UI in Enterprise Design Systems via Knowledge Graphs}

\author{Seonghyeon Cho, Chanjun Park$^{\dagger}$
\\
\\Soongsil University
\\
   \texttt{chosh040@soongsil.ac.kr, chanjun.park@ssu.ac.kr}
}

\begin{document}
\maketitle
\blfootnote{$^\dagger$ Corresponding Author}

\begin{abstract}
For enterprises to adopt Generative UI, generated interfaces must consistently adhere to their design systems. Yet large language models incur high inference costs, while pre-designing UIs for all user scenarios is impractical. To address this, we propose OGen\footnote{\url{https://github.com/SSU-NLP/OGen}}, an end-to-end framework that structures design systems as ontologies and supports UI generation within registered design systems using on-device small language models. OGen formalizes a design system as a knowledge graph based on the Atomic Design vocabulary. Given model-extracted requirements, the ontology deterministically derives the composition skeleton, while the model fills content within a closed candidate space. OGen validates generated specifications against the component registry and uses explicit fallbacks for unsupported nodes. OGen also provides OGen Studio, a visual authoring environment for ontologies, together with a rendering runtime, allowing it to be integrated as an add-on without replacing the existing application stack. In the same-model automatic evaluation, OGen placed requested components more completely than a catalog-based baseline. In a separate blinded study comparing systems with different model configurations, participants preferred OGen in 52 of 80 comparisons and the baseline in 16, with 12 ties. These results indicate that ontology-based structuring improves compliant UI generation with small models, and that the resulting system is preferred by users. A demo video is available at \url{https://youtu.be/TwNQbrsXHvw}.
\end{abstract}

\section{Introduction}
Recent LLM-based agents increasingly use external tools and service APIs to turn user requests into executable actions~\cite{yao2023reactsynergizingreasoningacting, schick2023toolformerlanguagemodelsteach, patil2023gorillalargelanguagemodel}. Interactive UI generation further extends such agents beyond text-only interaction by providing concrete, actionable interfaces~\cite{chen2026generativeinterfaceslanguagemodels, cao2025generativemalleableuserinterfaces}.

Generative UI systems typically choose between dynamic synthesis and developer-authored templates. The former is flexible but difficult to keep reliable and design-compliant, while the latter is robust but brittle outside predefined scenarios~\cite{cha2026design}. This trade-off is particularly problematic in enterprise settings, where generated interfaces must be accurate, consistent, and executable.

Several attempts have been made to mitigate these limitations, but many still rely heavily on the generative capabilities of high-performing large models. However, the core issue lies not only in model size, but also in the reliability and cost of generation. Without explicit structural constraints, free-form generation does not by itself guarantee renderable specifications or schema-compliant outputs~\cite{shen2025slot}. Moreover, even when each request is handled by a relatively inexpensive model, UI generation is a recurring interaction that occurs across many users~\cite{min2026gradualgenerationuserinterfaces}. As the serving scale grows, even small per-request costs can accumulate to a non-negligible level.

To address these challenges, we propose OGen, an end-to-end framework that structures design systems as ontologies and supports UI generation within registered design systems using on-device small language models. OGen represents an enterprise design system as an ontology and allows the model to reference this knowledge graph to select and compose UIs appropriate for user requests. Unlike existing approaches that delegate UI generation to the model’s free-form generative capability, OGen deterministically derives composition skeletons from model-extracted requirements through ontology traversal, while the model fills content within a closed candidate space. Generated specifications are checked against the design system,

\begin{figure*}[t]
    \centering
    \includegraphics[width=0.80\linewidth]{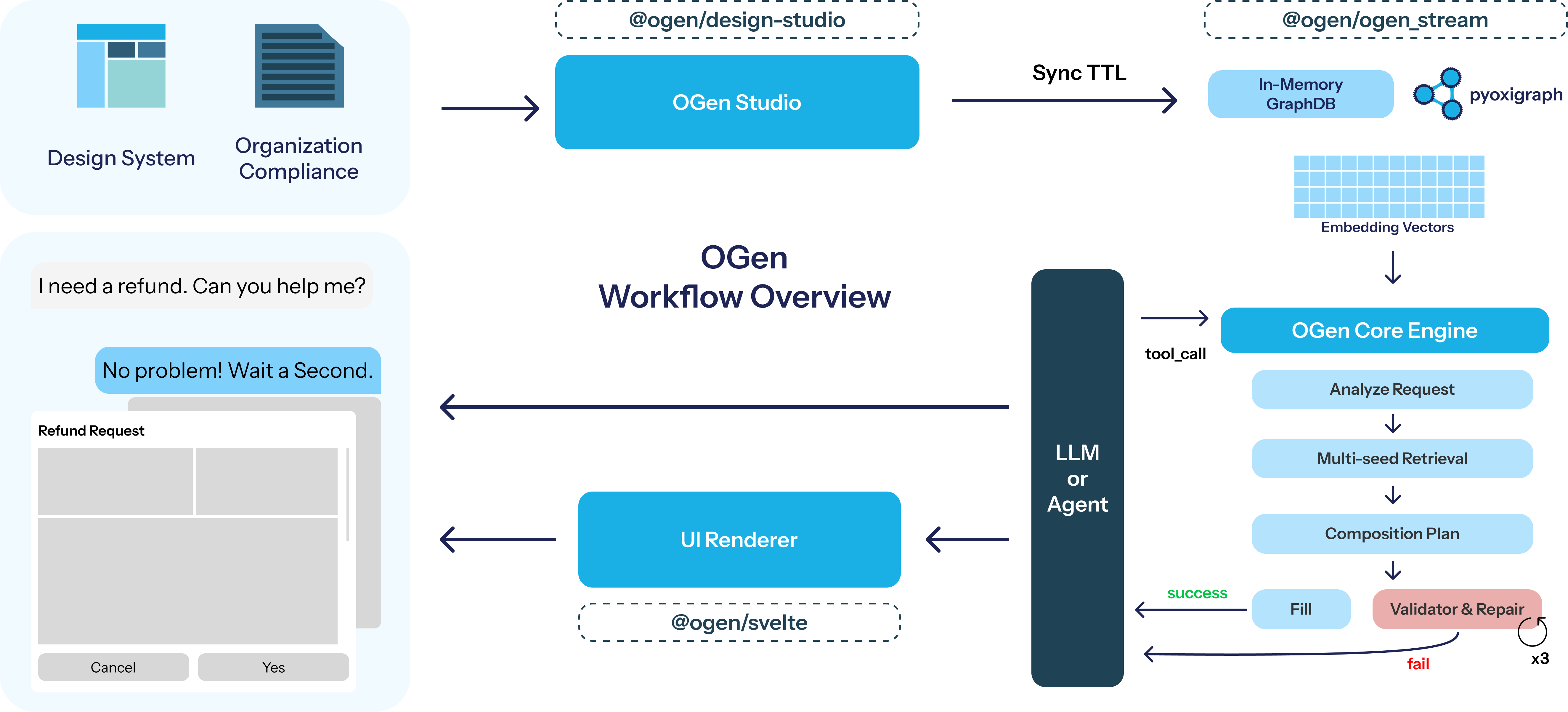}
    \caption{Overview of the OGen workflow. OGen Studio manages design-system ontologies, OGen Core synthesizes validated UI specifications through a closed-world pipeline, and the UI Renderer renders them as interactive interfaces within the conversational flow.}
    \label{fig:sys_over}
\end{figure*}

\noindent with unsupported nodes mapped to an explicit fallback. This pipeline supports UI serving with on-device small models, although request-analysis and validation failures can still prevent successful generation.

Experimental results show that, under the same small-model setting, OGen achieves higher UI composition completeness than a simple catalog-based environment by placing requested components more completely. In a separate study comparing systems with different model configurations, participants preferred OGen in 52 of 80 comparisons.

Accordingly, the contributions of this paper are as follows. 
\textbf{(1) Ontologization of UI.} We formalize design-system components and composition relations as a reusable Resource Description Framework (RDF) and Turtle (TTL) knowledge graph based on Atomic Design.
\textbf{(2) On-device generation.} The ontology deterministically derives composition skeletons, while an on-device small model extracts requirements and fills content. 
\textbf{(3) End-to-end integration.} OGen provides tool-call-based generation and frontend parsing and rendering as an add-on to existing application stacks.

\section{Related Work}\label{sec:rw}
Prior research on UI generation for task-oriented systems falls into two trajectories. The first uses predefined templates for stability and predictable input collection, as in Dialogflow and Rasa~\cite{bocklisch2017rasaopensourcelanguage, larson2022surveyintentclassificationslotfilling}; these are robust but limited by fixed coverage and costly to extend. The second lets models generate declarative UI specifications (e.g., JSON or code) rendered client-side~\cite{lu2023ui, liu2024crowdgenui}. Recently, \citet{chen2026generativeinterfaceslanguagemodels} showed that having frontier LLMs proactively generate interfaces substantially improves user experience over chat-only baselines, establishing the value of the generative-UI paradigm. However, such free-form generation—typically driven by large frontier models—does not guarantee adherence to a target design system, and its reliance on cloud-scale inference is ill-suited to on-device or high-volume serving.

A complementary line constrains generation toward a valid space. Grammar- and schema-constrained decoding improves syntactic validity but does not enforce design-system compliance, and retrieval alone does not ensure that requested components are actually placed. Prior work has also mapped domain ontologies to UI structure~\cite{szilagyi2024ontoformsuserinterfacestructure} or used graph-based context to ground LLM outputs~\cite{Tian2023GraphNP}. Yet these efforts are not operationalized for end-to-end Tool UI serving, where outputs must match a runtime component registry and pass property-level validation, nor are they demonstrated with on-device small models.

OGen addresses this gap by combining ontology-guided composition, registry and property validation, and explicit fallbacks in an integrated framework for on-device small models.

\section{OGen}\label{sec:3}
Figure~\ref{fig:sys_over} illustrates the OGen workflow.

\begin{figure*}[t]
    \centering

    \begin{subfigure}[t]{0.45\textwidth}
        \centering
        \includegraphics[width=\linewidth]{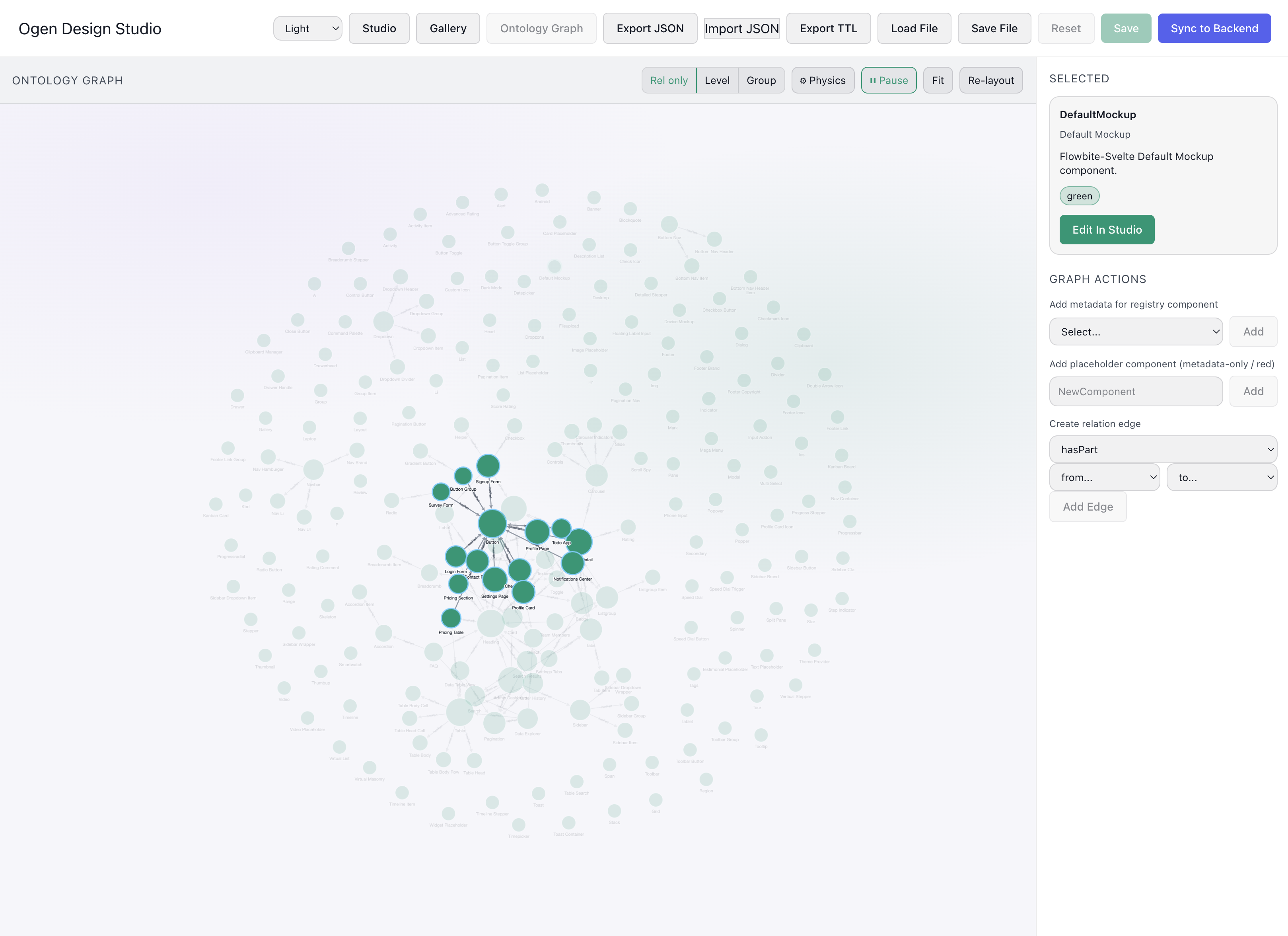}
        \caption{Knowledge-graph view}
        \label{fig:first}
    \end{subfigure}
    \hfill
    \begin{subfigure}[t]{0.45\textwidth}
        \centering
        \includegraphics[width=\linewidth]{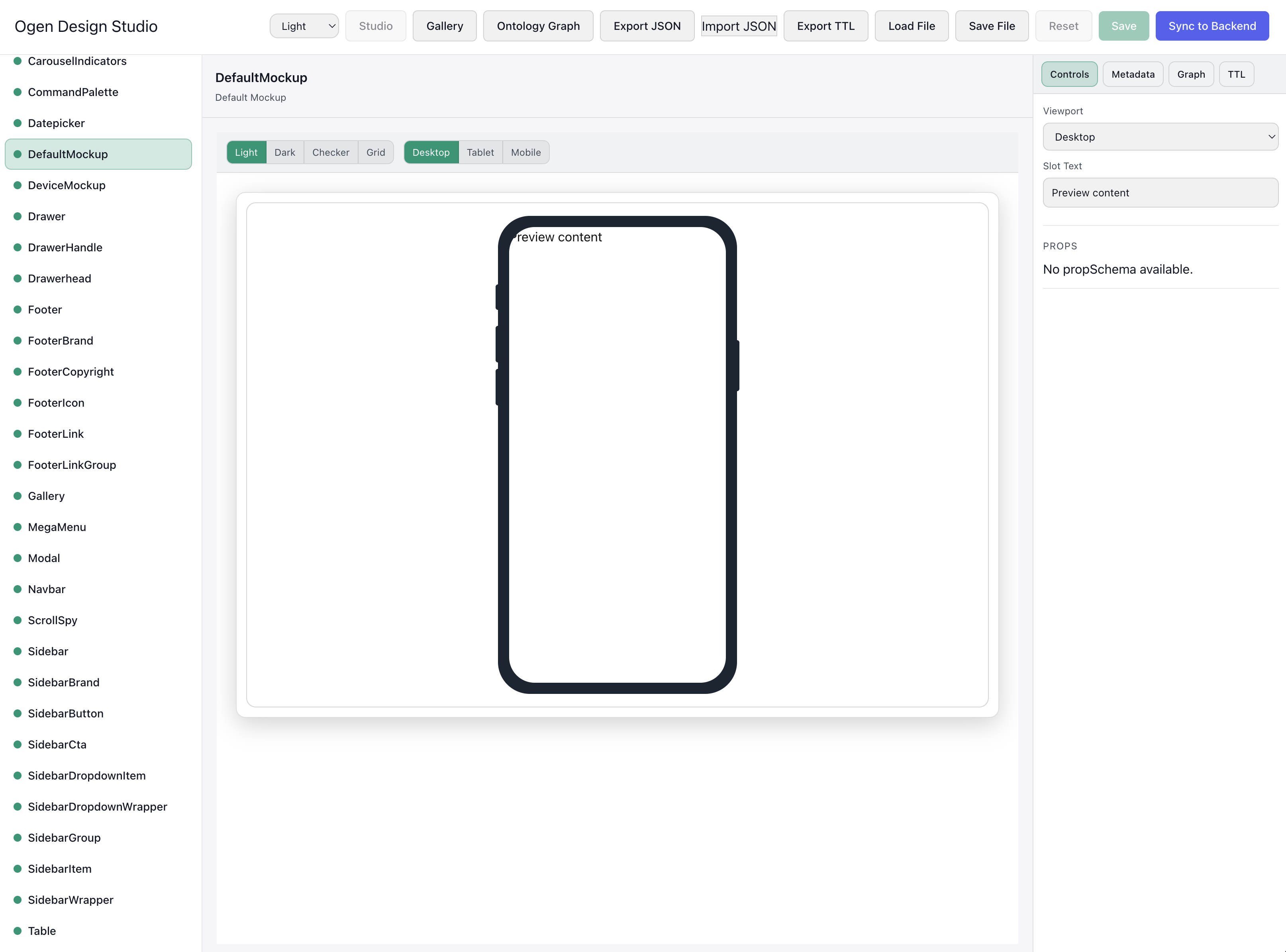}
        \caption{Component inspector}
        \label{fig:second}
    \end{subfigure}

    \caption{OGen Studio. (a) The knowledge-graph view allows developers to inspect and edit components and their composition relations. (b) The component inspector shows the actual rendering result together with metadata and properties. Ontology authoring is performed as a visual task rather than through direct TTL editing.}
    \label{fig:two_subfigures}
\end{figure*}

\subsection{Why OGen?}\label{sec:why_ogen}
\paragraph{Managing Design System Components}
Formalizing a design system as an ontology typically requires directly editing TTL documents, which imposes a substantial authoring burden. To mitigate this burden, OGen provides OGen Studio, a Storybook-inspired management interface. Developers can inspect component hierarchies and composition relations through a knowledge-graph view (Figure~\ref{fig:first}), edit each component’s metadata and composition relations such as \texttt{hasPart}, and preview the actual rendering result (Figure~\ref{fig:second}). The edited graph is immediately synchronized with the backend and reflected in generation. As a result, ontology management is transformed from code-level editing into a visual management task.

\begin{figure}[t]
    \centering
    \includegraphics[width=\linewidth]{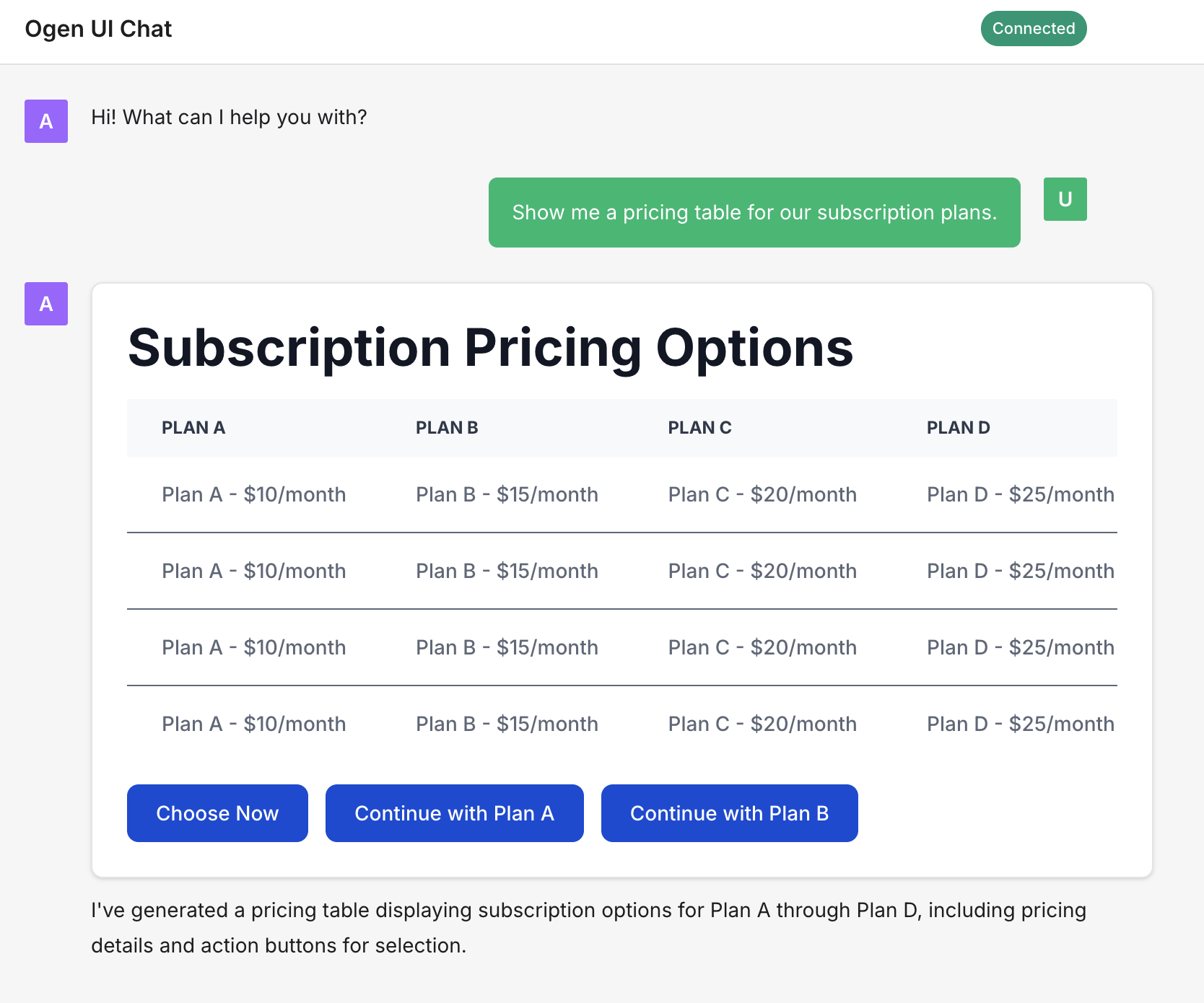}
    \caption{Example in-use interaction. Given a user request for a pricing table (\texttt{Show me a pricing table for our subscription plans.}), OGen responds with an inline interactive UI containing a subscription pricing table and action buttons.}
    \label{fig:Fig09}
\end{figure}

\paragraph{Framework-Agnostic Tool Packaging}
The OGen generation pipeline is exposed as a pure function-call interface independent of any particular agent framework. Its core engine is provided as a framework-agnostic Python library, allowing developers to incorporate OGen as a tool into arbitrary agent stacks. In this setup, the host assistant model decides \emph{when} and \emph{what} to display, while OGen Core handles UI synthesis and constraint enforcement using its symbolic engine and small model.

\paragraph{Streaming Tool Rendering}
OGen Runtime receives agent-generated responses as a stream and parses interleaved tool-call results in real time, rendering them as interactive UIs. This enables textual explanations and interactive interfaces to be presented within a single conversational flow, allowing users to engage with generated UIs without switching to a separate screen.

\subsection{System Architecture}\label{sec:system_architecture}
As an end-to-end framework, OGen consists of three layers: a UI ontology that formalizes domain knowledge, a frontend that supports stream parsing, rendering, and ontology authoring through OGen Runtime and Studio, and OGen Core, a backend that synthesizes user requests into UI specifications.

\paragraph{UI Ontology}
The UI ontology defines nodes and relations inspired by the Atomic Design pattern, in which larger components are composed from minimal units. Each design-system component is represented as a node with a hierarchical type—Atom, Molecule, Organism, or Template. Composition relations are represented by \texttt{hasPart}, and component property specifications are provided as component-specific JSON Schemas (\texttt{propSchema}). This type hierarchy and composition graph define the closed design space referenced during generation. The identifier of each node is conventionally aligned with the key of the corresponding component in the frontend component registry, ensuring consistency between generation and rendering. A representative ontology node and its format are shown in Appendix~\ref{app:ontology}.

\paragraph{OGen Runtime and Studio}
The reference frontend and OGen Studio are implemented in Svelte and TypeScript.OGen Runtime parses agent responses received via Server-Sent Events (SSE), maps UI-JSON specifications to the component registry, and recursively renders nested components. The UI-JSON and registry contract is framework independent: we additionally implement a React renderer that consumes the same tree and metadata interfaces and connects them to a Material UI (MUI) registry. OGen Studio provides the ontology authoring and visualization environment described above. Authored graphs are synchronized with the backend and immediately used for generation.

\paragraph{OGen Core}
The backend, OGen Core, is implemented in Python and operates as a multi-stage closed-world synthesis pipeline. Its core design is a separation of roles: the ontology deterministically derives the \emph{composition skeleton} from model-extracted requirements, while a small model performs \emph{requirement extraction and content generation}. The pipeline consists of the following five stages:

\begin{itemize}
    \item \textbf{(1) Requirement analysis:} A reasoning model extracts the user intent, required components, and anchor candidates from the natural-language request.
    \item \textbf{(2) Multi-seed retrieval:} Each required component is embedded, and the top-$k$ type-consistent candidates are retrieved from the knowledge graph.
    \item \textbf{(3) Composition planning:} A slot tree, or skeleton, is deterministically derived from the ontology’s composition relations (\texttt{hasPart}) and blueprints, allowing the graph to determine the structure, types, and cardinalities.
    \item \textbf{(4) Fill:} A small model generates only the content properties for each slot, and constrained decoding can be used to restrict outputs to the allowed set of components.
    \item \textbf{(5) Validation and repair:} Membership, schema conformity, composition rules, and completeness are validated and repaired within a maximum number of iterations when violations occur. After retries are exhausted, OGen replaces nodes of unregistered types with a reserved fallback component while retaining their children.
\end{itemize}

\section{Evaluation and Results}\label{sec:eval_res}
To evaluate OGen in practice, we address three research questions. First, does ontology grounding improve generation completeness beyond retrieval augmentation or decoding constraints? Second, does this improvement persist across small models? Third, does improved generation quality translate into end-user preference? We answer these questions through programmatic evaluation and a blinded user study.

\begin{table*}[t]
    \centering
    \setlength{\tabcolsep}{3pt}
    \begin{tabular}{llCCCCCCCCCCCC}
        \toprule
        & & \multicolumn{4}{c}{Catalog} & \multicolumn{4}{c}{RAG} & \multicolumn{4}{c}{OGen (ours)} \\
        \cmidrule(lr){3-6} \cmidrule(lr){7-10} \cmidrule(lr){11-14}
        Model & Size & Ex & Fu & Me & Re & Ex & Fu & Me & Re & Ex & Fu & Me & Re \\
        \midrule
        SmolLM2 & 135M & \textbf{0.263} & \textbf{0.066} & \textbf{0.284} & \textbf{0.284} & 0.263 & 0.063 & 0.263 & 0.263 & 0.000 & 0.000 & 0.000 & 0.000 \\
        gemma-3 & 270M & 0.026 & 0.000 & 0.026 & 0.026 & \textbf{0.053} & 0.000 & 0.053 & \textbf{0.053} & 0.000 & 0.000 & \textbf{1.000} & 0.000 \\
        fc-it & 270M & \textbf{0.921} & 0.025 & \textbf{0.921} & \textbf{0.921} & 0.921 & 0.021 & 0.921 & 0.921 & 0.632 & \textbf{0.543} & 0.725 & 0.725 \\
        Qwen3 & 0.6B & 0.868 & 0.408 & 0.868 & 0.868 & 0.868 & 0.399 & 0.868 & 0.868 & \textbf{0.921} & \textbf{0.814} & \textbf{0.978} & \textbf{0.952} \\
        Llama-3.2 & 1.2B & 0.974 & 0.619 & 0.996 & 0.996 & \textbf{0.974} & 0.634 & \textbf{0.996} & \textbf{0.996} & 0.921 & \textbf{0.834} & 0.983 & 0.983 \\
        Qwen2.5 & 1.5B & 0.974 & 0.012 & 0.974 & 0.974 & \textbf{0.974} & 0.012 & 0.974 & 0.974 & 0.868 & \textbf{0.684} & \textbf{0.990} & \textbf{0.983} \\
        \bottomrule
    \end{tabular}
    \caption{Generation performance across models and conditions ($n{=}38$ per model, temperature $0$, single model, constrained decoding applied to all conditions). Ex, Fu, Me, and Re denote executable, fulfillment, membership, and render rate, respectively. \textbf{fc-it} denotes functiongemma-270m-it.}
    \label{tab:matrix}
\end{table*}

\subsection{Experimental Setup}\label{sec:exp_setup}
We run all experiments locally on an Apple Silicon MacBook. Appendix~\ref{app:env} details the serving environment and model configurations.

\paragraph{Design Systems} Our primary evaluation adopts Flowbite-Svelte\footnote{\url{https://flowbite-svelte.com/}}, a public open-source component library. We automatically collect $205$ actually renderable components and construct a catalog in which each identifier exactly matches a key in the Svelte registry. For a cross-framework check, we also connect a React runtime to MUI\footnote{\url{https://mui.com/material-ui/}}. Its registry exposes $74$ identifiers: $49$ direct MUI exports, four thin layout/runtime adapters, and $21$ screen compositions. The corresponding ontology covers $37$ of the $43$ design-system-independent capabilities used by our tasks. In both systems, catalog identifiers are checked against the actual runtime registry, preventing evaluation contamination from components that are specified but not renderable.

\paragraph{Evaluation Dataset and Metrics}
We generate evaluation tasks using a frontier LLM, after which the authors manually inspect them. Each task pairs a natural-language request with a set of required UI capabilities drawn from a design-system-independent dictionary of atomic UI capabilities, such as text input, toggle, and data table.

We evaluate generated UIs by their renderability on the target design system and fulfillment of the user request, reporting four primary metrics—Executable, Fulfillment, Membership, and Render rate—with detailed definitions in Appendix~\ref{app:metrics}.

\subsection{Baseline}\label{sec:catalog_vs_ogen}
To isolate the contribution of ontology grounding, we compare OGen with catalog-based baselines under the same small-model setting, using RAG and constrained decoding as control conditions. The baselines differ in how components are provided. Catalog provides the full component list in the context, whereas RAG provides only request-relevant components through embedding-based top-$k$ retrieval. The comparisons reported in Table~\ref{tab:matrix} apply grammar-constrained decoding to all conditions.

\subsection{Does Ontology Grounding Improve UI Generation?}\label{sec:res_completeness}
We first isolate the effect of ontology grounding on a single small model, Qwen3-0.6B, holding the model fixed across conditions. The Qwen3 row in Table~\ref{tab:matrix} shows that, under a fixed 0.6B model, OGen substantially improves requested-component fulfillment while maintaining high executability. The constrained Catalog and RAG baselines produce executable outputs, but their fulfillment remains limited to $0.408$ and $0.399$, respectively. In contrast, OGen improves fulfillment to $0.814$, while also increasing executability from $0.868$ to $0.921$ and membership from $0.868$ to $0.978$ over the RAG baseline.

Across $38$ tasks and five paired seeds, a matched structure ablation with byte-identical retrieved component sets yields executable and fulfillment gains of $+0.121$ and $+0.180$ over flat composition; the gain is clear on in-catalog tasks, while out-of-catalog results remain inconclusive (Appendix~\ref{app:structure_ablation}).
The independently authored design-system check is inconclusive, while React/MUI preserves the structural advantage on fully supported tasks, supporting the implemented integrations rather than unrestricted generality (Appendix~\ref{app:ds_framework_checks}).

\subsection{Do Fulfillment Gains Persist Across Small Models?}\label{sec:rob_fail}
Beyond the Qwen3 setting, Table~\ref{tab:matrix} compares OGen with two constrained baselines across six small models under the same experimental setting. This comparison tests whether the fulfillment gains persist across models, rather than being explained by access to the full catalog, retrieved candidates, or constrained decoding alone.

\paragraph{Cross-model results}
The results show that OGen’s completeness improvement is not confined to a specific model. For sufficiently capable instruct models that can perform tool calls and follow structural instructions, OGen consistently achieves higher fulfillment than RAG. The improvement ranges from $+0.200$ for Llama-3.2 to $+0.672$ for Qwen2.5, with corresponding gains of $+0.522$ for functiongemma-it and $+0.415$ for Qwen3. This pattern indicates that ontology grounding improves component placement beyond what is obtained from retrieval and constrained decoding alone. However, executability decreases relative to RAG for functiongemma-it ($0.921$ to $0.632$), Llama-3.2 ($0.974$ to $0.921$), and Qwen2.5 ($0.974$ to $0.868$), showing that fulfillment gains do not imply uniformly higher reliability.

\paragraph{Failure analysis}
In contrast, OGen is not reliable for the smallest model and the non-instruct model. SmolLM2-135M fails to produce a valid OGen output, yielding zero scores across all metrics. gemma-3-270M, a non-instruct base model, also fails to produce a renderable OGen tree, although its membership score is $1.000$, indicating that the generated node remains within the closed catalog but does not form an executable or renderable specification. These failures suggest that OGen still requires a minimum level of instruction following and tool-use capability in the upstream analysis and planning stages. Thus, the main benefit of OGen lies in converting valid but under-specified outputs into more complete component structures grounded in the ontology.

\begin{figure}[t]
    \centering
    \includegraphics[width=0.95\linewidth]{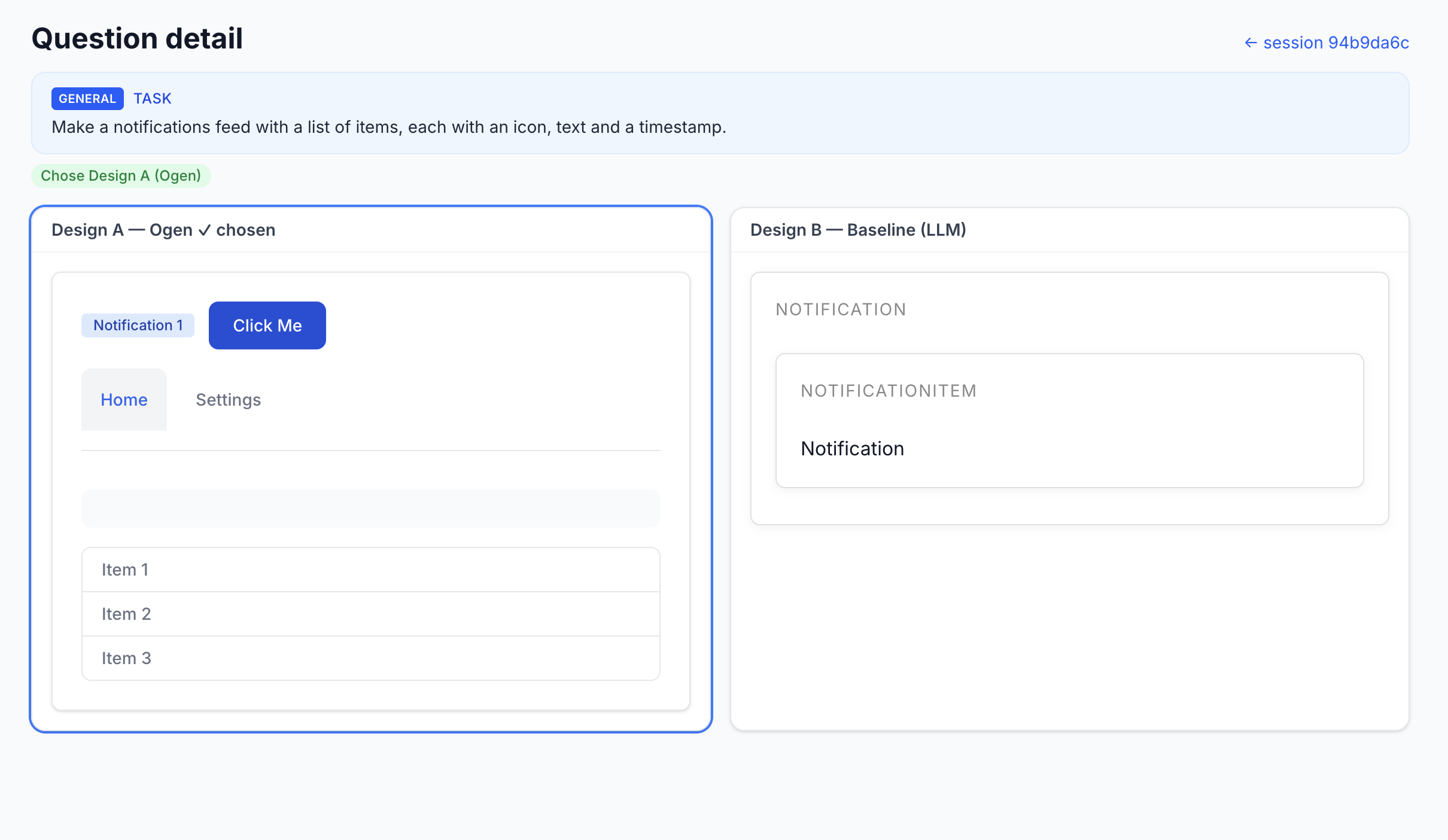}
    \caption{Example of the pairwise evaluation. For a single request, UIs generated by two systems are presented side by side. OGen (Design A) produces a complete screen with icons, a list, and tabs, whereas the baseline (Design B) degenerates into a single-item output. In the actual study, condition labels were hidden and outputs were shown in randomized left--right order; labels are shown here only for explanation.}
    \label{fig:arena}
\end{figure}

\subsection{Do Users Prefer OGen?}\label{sec:res_user}
\paragraph{Study design}
We conduct a blinded pairwise A/B user study to evaluate whether users prefer UIs generated by the OGen system. OGen used a 35B model to select the screen type and prune candidate components, then a 0.6B model to fill the layout. Eight participants evaluate $10$ sampled requests each, yielding $80$ pairwise comparisons across $16$ UI screen types. As shown in Figure~\ref{fig:arena}, for each request, participants choose the more appropriate UI, or a tie, from two randomly ordered system outputs. Additional details on the task pool, participant composition, and study interface are provided in Appendix~\ref{app:user_study}.

\begin{figure}[t]
    \centering
    \includegraphics[width=0.95\linewidth]{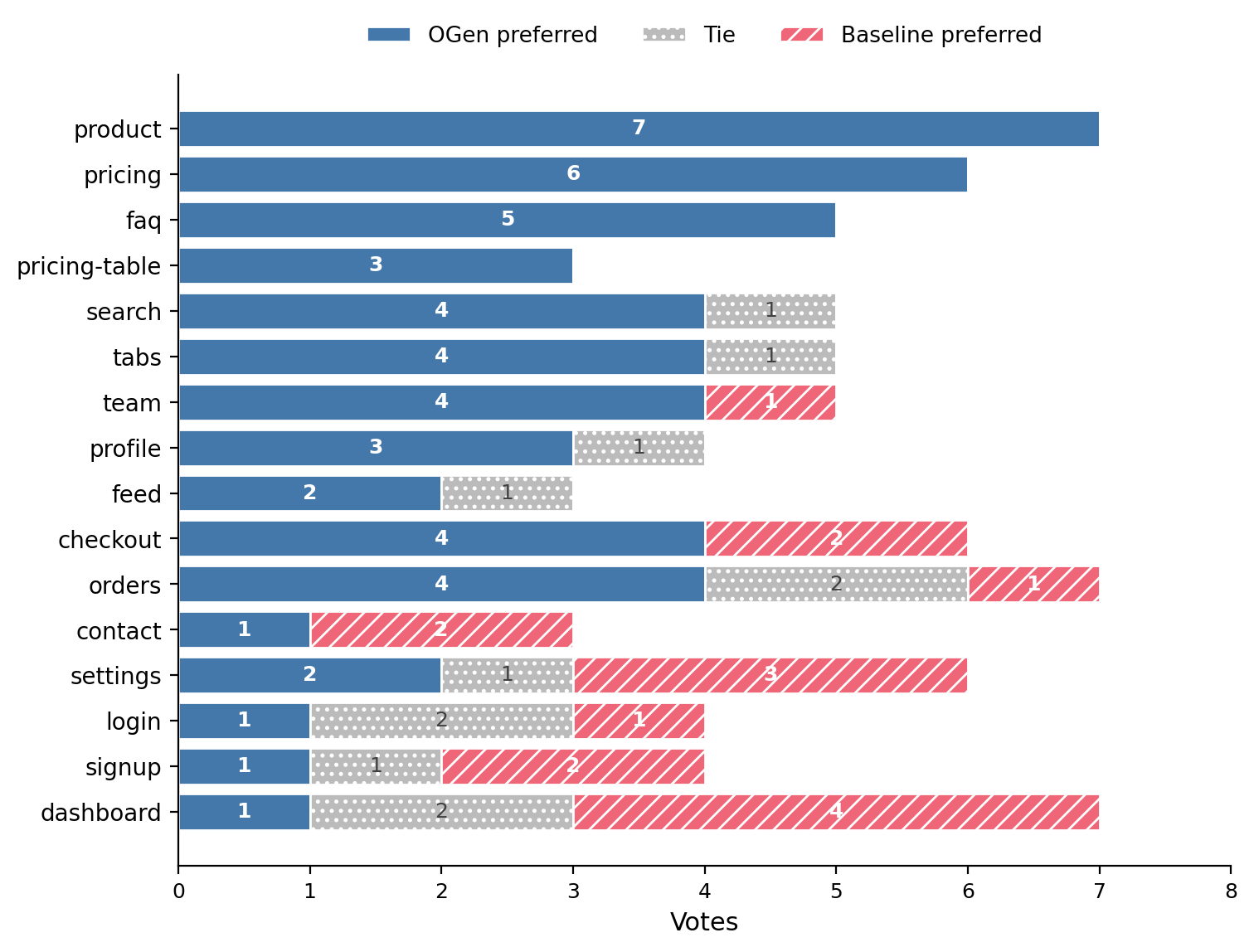}
    \caption{Preference breakdown by task type. Each bar shows the number of votes for OGen, tie, and baseline for a given screen type, sorted in descending order by the OGen preference rate. Content-rich screens at the top, such as product, pricing, and FAQ, are unanimously preferred for OGen, whereas the baseline leads on lower-content screens at the bottom, such as dashboard, settings, and signup.}
    \label{fig:survey}
\end{figure}

\paragraph{Overall preference}
Figure~\ref{fig:survey} summarizes the results of $80$ pairwise comparisons: OGen is preferred in $52$ cases, the baseline in $16$, with $12$ comparisons marked as ties. Excluding ties, OGen achieves a preference rate of $76.5\%$ over $68$ non-tie comparisons. This preference is consistent not only in aggregate but also at the participant level, with all eight participants preferring OGen at least as often as the baseline.

\paragraph{Preference by Screen Type}
In this exploratory breakdown by task type, OGen receives more preferences for screens such as product, pricing, and FAQ pages, whereas the baseline sometimes performs better on dashboard and settings pages. These observations do not establish screen content density as the cause of the preference differences.

\section{Conclusion}
We presented OGen, an ontology-grounded framework for UI generation with on-device small models. Across evaluated instruction-following models, ontology-derived composition improved component fulfillment over catalog and retrieval baselines, and users preferred OGen in the pairwise study. Future work will expand component coverage and evaluate generalization to additional independently authored enterprise-scale design systems and frontend frameworks.

\section*{Limitations}
First, OGen Studio and the full conversational demo remain Svelte-based; React/MUI is evaluated through a focused runtime demo and programmatic tests. Second, OGen requires sufficient instruction-following ability for requirement analysis; extremely small or non-instruct models can fail to produce valid trees. Third, fulfillment measures component coverage, not content correctness, data or action binding, or layout and interaction validity, and does not penalize unnecessary components. Our rendering audits and basic browser interaction tests do not constitute systematic visual-quality or end-to-end task evaluation. Fourth, generality beyond the two implemented stacks remains unproven. The independently authored design-system check is inconclusive, and MUI reuses the same capability vocabulary with incomplete coverage. Fifth, the user study includes eight participants providing repeated judgments. Preference counts are descriptive; statistical significance accounting for participant and task dependence has not been established.

\section*{Ethical Statement}
The user study involved volunteer participants on an informed and voluntary basis, with no personally identifiable information collected and all responses anonymized and used only in aggregate. The evaluation tasks were synthetically generated with a large language model and inspected by the authors, and contain no personal, sensitive, or copyrighted data. All software is released as open source under the MIT license, and the evaluated Flowbite-Svelte and MUI libraries are publicly available under open-source licenses.

\section*{Acknowledgements}
This work was supported by the Korea Internet \& Security Agency (KISA) grant funded by the Korea government (PIPC) (No. RS-2026-25526342, Development of Technologies for Preventing Sensitive Information Inference and Risk Assessment in Foundation Model Operations). 
This work was also supported by the National Research Foundation of Korea (NRF) grant funded by the Korea government (MSIT) (RS-2026-25483747). 
This research was supported by the Culture, Sports and Tourism R\&D Program through the Korea Creative Content Agency grant funded by the Ministry of Culture, Sports and Tourism in 2026 (Project Name: Develop AI agent technology to connect knowledge through public cultural facility-based discussion and communication, Project Number: RS-2026-25520645). 
This work was supported by the Institute of Information \& Communications Technology Planning \& Evaluation(IITP)-Innovative Human Resource Development for Local Intellectualization program grant funded by the Korea government(MSIT) (IITP-2026-RS-2022-00156360)
Lastly, we gratefully acknowledge VESSL for providing GPU resources.

\bibliography{custom}

@misc{yao2023reactsynergizingreasoningacting,
      title={ReAct: Synergizing Reasoning and Acting in Language Models}, 
      author={Shunyu Yao and Jeffrey Zhao and Dian Yu and Nan Du and Izhak Shafran and Karthik Narasimhan and Yuan Cao},
      year={2023},
      eprint={2210.03629},
      archivePrefix={arXiv},
      primaryClass={cs.CL},
      url={https://arxiv.org/abs/2210.03629}, 
}

@misc{schick2023toolformerlanguagemodelsteach,
      title={Toolformer: Language Models Can Teach Themselves to Use Tools}, 
      author={Timo Schick and Jane Dwivedi-Yu and Roberto Dessì and Roberta Raileanu and Maria Lomeli and Luke Zettlemoyer and Nicola Cancedda and Thomas Scialom},
      year={2023},
      eprint={2302.04761},
      archivePrefix={arXiv},
      primaryClass={cs.CL},
      url={https://arxiv.org/abs/2302.04761}, 
}

@misc{patil2023gorillalargelanguagemodel,
      title={Gorilla: Large Language Model Connected with Massive APIs}, 
      author={Shishir G. Patil and Tianjun Zhang and Xin Wang and Joseph E. Gonzalez},
      year={2023},
      eprint={2305.15334},
      archivePrefix={arXiv},
      primaryClass={cs.CL},
      url={https://arxiv.org/abs/2305.15334}, 
}

@misc{chen2026generativeinterfaceslanguagemodels,
      title={Generative Interfaces for Language Models}, 
      author={Jiaqi Chen and Yanzhe Zhang and Yutong Zhang and Yijia Shao and Diyi Yang},
      year={2026},
      eprint={2508.19227},
      archivePrefix={arXiv},
      primaryClass={cs.CL},
      url={https://arxiv.org/abs/2508.19227}, 
}

@misc{cao2025generativemalleableuserinterfaces,
      title={Generative and Malleable User Interfaces with Generative and Evolving Task-Driven Data Model}, 
      author={Yining Cao and Peiling Jiang and Haijun Xia},
      year={2025},
      eprint={2503.04084},
      archivePrefix={arXiv},
      primaryClass={cs.HC},
      url={https://arxiv.org/abs/2503.04084}, 
}

@misc{min2026gradualgenerationuserinterfaces,
      title={Gradual Generation of User Interfaces as a Design Method for Malleable Software}, 
      author={Bryan Min and Peiling Jiang and Zhicheng Huang and Haijun Xia},
      year={2026},
      eprint={2601.17975},
      archivePrefix={arXiv},
      primaryClass={cs.HC},
      url={https://arxiv.org/abs/2601.17975}, 
}

@inproceedings{cha2026design,
  title={Design System-Compliant User Interface Generation with LLM Agents: A Comparative Study of Context Engineering Strategies},
  author={Cha, Seungeon and Jo, Sunghyun and Shin, Jongho and Seo, Kyoungwon},
  booktitle={Proceedings of the Extended Abstracts of the 2026 CHI Conference on Human Factors in Computing Systems},
  pages={1--10},
  year={2026}
}

@inproceedings{shen2025slot,
  title={SLOT: Structuring the Output of Large Language Models},
  author={Shen, Zhengyuan and Wang, Darren Yow-Bang and Mishra, Soumya Smruti and Xu, Zhichao and Teng, Yifei and Ding, Haibo},
  booktitle={Proceedings of the 2025 Conference on Empirical Methods in Natural Language Processing: Industry Track},
  pages={472--491},
  year={2025}
}

@misc{szilagyi2024ontoformsuserinterfacestructure,
      title={OntoForms: User interface structure from a domain ontology}, 
      author={Bruno Szilagyi and Edelweis Rohrer and Regina Motz},
      year={2024},
      eprint={2408.02130},
      archivePrefix={arXiv},
      primaryClass={cs.SE},
      url={https://arxiv.org/abs/2408.02130}, 
}

@misc{bocklisch2017rasaopensourcelanguage,
      title={Rasa: Open Source Language Understanding and Dialogue Management}, 
      author={Tom Bocklisch and Joey Faulkner and Nick Pawlowski and Alan Nichol},
      year={2017},
      eprint={1712.05181},
      archivePrefix={arXiv},
      primaryClass={cs.CL},
      url={https://arxiv.org/abs/1712.05181}, 
}

@inproceedings{Tian2023GraphNP,
  title={Graph Neural Prompting with Large Language Models},
  author={Yijun Tian and Huan Song and Zichen Wang and Haozhu Wang and Ziqing Hu and Fang Wang and N. Chawla and Panpan Xu},
  booktitle={AAAI Conference on Artificial Intelligence},
  year={2023},
  url={https://api.semanticscholar.org/CorpusID:263152125}
}

@article{liu2024crowdgenui,
  title={CrowdGenUI: Aligning LLM-Based UI Generation with Crowdsourced User Preferences},
  author={Liu, Yimeng and Sra, Misha and Xiao, Chang},
  journal={arXiv preprint arXiv:2411.03477},
  year={2024}
}

@misc{larson2022surveyintentclassificationslotfilling,
      title={A Survey of Intent Classification and Slot-Filling Datasets for Task-Oriented Dialog}, 
      author={Stefan Larson and Kevin Leach},
      year={2022},
      eprint={2207.13211},
      archivePrefix={arXiv},
      primaryClass={cs.CL},
      url={https://arxiv.org/abs/2207.13211}, 
}

@article{lu2023ui,
  title={Ui layout generation with llms guided by ui grammar},
  author={Lu, Yuwen and Tong, Ziang and Zhao, Qinyi and Zhang, Chengzhi and Li, Toby Jia-Jun},
  journal={arXiv preprint arXiv:2310.15455},
  year={2023}
}

@misc{reimers2019sentencebertsentenceembeddingsusing,
      title={Sentence-BERT: Sentence Embeddings using Siamese BERT-Networks}, 
      author={Nils Reimers and Iryna Gurevych},
      year={2019},
      eprint={1908.10084},
      archivePrefix={arXiv},
      primaryClass={cs.CL},
      url={https://arxiv.org/abs/1908.10084}, 
}

\clearpage
\newpage
\appendix

\section{Ontology Format}\label{app:ontology}
Each design-system component is a node whose type is one of the Atomic Design classes (\texttt{Atom}, \texttt{Molecule}, \texttt{Organism}, or \texttt{Template}). Composition is declared with \texttt{ex:hasPart}, per-component properties with \texttt{ex:propSchema} (a JSON Schema literal), and deterministic arrangement with \texttt{ex:layout} (a layout-tree literal that the engine expands into the composition skeleton). The node identifier is the key used by the frontend component registry, so a generated node maps directly to a renderable component. A representative node is shown below.

\begin{snugshade}
\begin{verbatim}
ex:SearchBar a ex:Molecule ;
  rdfs:label "SearchBar" ;
  ex:hasPart ex:TextInput,
             ex:Button ;
  ex:propSchema "{...JSON Schema...}" ;
  ex:layout    "{...layout tree...}" .
\end{verbatim}
\end{snugshade}

\section{Serving Environment}\label{app:env}
\paragraph{Hardware and serving}
All experiments run fully on-device on a single Apple MacBook Pro (M4 Pro, 24GB unified memory).
Every model reported in Table~\ref{tab:matrix} is served locally through oMLX\footnote{\url{https://github.com/jundot/omlx}}, an MLX-based inference server that exposes an OpenAI-compatible endpoint on \texttt{localhost}, using bf16 or 4-bit quantization depending on the model.

\paragraph{Pipeline components}
Anchor and retrieval embeddings are computed on-device with the \texttt{all-MiniLM-L6-v2}~\cite{reimers2019sentencebertsentenceembeddingsusing} sentence-transformer, and the design-system ontology is stored in a local pyoxigraph~\footnote{\url{https://pyoxigraph.readthedocs.io/en/stable}} triplestore.
Grammar-constrained decoding, when enabled, is enforced through the serving stack so that generated node types are restricted to the allowed component set.

\paragraph{Evaluation settings}
In the automatic evaluation in Table 1, the same model performed request analysis and content generation at temperature 0 (greedy decoding). In the preference study, OGen used a 35B model for screen selection and component pruning and a 0.6B model for content generation. The baseline used only the 0.6B model to generate the entire UI in one pass from the full catalog. Constrained decoding is applied to all conditions to control for decoding constraints; this does not ensure equal renderability across conditions. Overall, this setup mirrors the intended on-device serving scenario: the reported numbers reflect what is achievable with small models running locally on commodity hardware, without reliance on frontier or cloud inference.

\begin{table}[t]
    \centering
    \footnotesize
    \setlength{\tabcolsep}{3.5pt}
    \begin{tabular}{p{0.34\linewidth}p{0.58\linewidth}}
        \toprule
        \textbf{Item} & \textbf{Description} \\
        \midrule
        Study type & Blinded pairwise A/B \\
        Systems & OGen vs. baseline \\
        Participants & 8 \\
        Requests & 10 \\
        Total comparisons & 80 pairwise votes \\
        Task pool & 16 UI screen types \\
        Presentation & Randomized left--right order \\
        Response options & Left, Right, or Tie \\
        Optional feedback & Free-text rationale \\
        \bottomrule
    \end{tabular}
    \caption{Summary of the user study setup.}
    \label{tab:user_study_setup}
\end{table}

\section{Evaluation Metrics}\label{app:metrics}
We report four complementary metrics, all computed programmatically from the generated specification and the target component registry, without any LLM-based judgment. Table~\ref{tab:evaluation_metrics} lists their definitions, and we clarify the key distinctions below.

\begin{table}[h]
    \centering
    \small
    \setlength{\tabcolsep}{4pt}
    \begin{tabular}{p{0.25\linewidth}p{0.68\linewidth}}
        \toprule
        \textbf{Metric} & \textbf{Definition} \\
        \midrule
        \textbf{Executable} &
        All nodes exist in the registry and their properties conform to the component-specific JSON Schemas. \\
        \textbf{Fulfillment} &
        Proportion of required capabilities filled by components that are actually rendered. \\
        \textbf{Membership} &
        Proportion of node types that belong to the closed catalog. \\
        \textbf{Render rate} &
        Proportion of renderable nodes. \\
        \bottomrule
    \end{tabular}
    \caption{Evaluation metrics used to assess renderability and request fulfillment.}
    \label{tab:evaluation_metrics}
\end{table}

\section{Details of User Study}\label{app:user_study}

\paragraph{Study Design}
We conduct a blinded pairwise A/B study to evaluate user preference between UIs generated by OGen and those generated by the baseline system. For each request, participants are shown two generated UIs in randomized left-right order and asked to select the one that better fits the task. Participants may also select a tie when the two outputs are judged equally appropriate. Table~\ref{tab:user_study_setup} summarizes the study configuration.

\paragraph{Participants}
The study involves eight participants, including practitioners in relevant fields and undergraduate or graduate-level participants. Participants are not informed which system generated each UI, ensuring that their judgments are based only on the presented interfaces.

\paragraph{Task Pool}
The task pool covers 16 UI screen types, including product, pricing, FAQ, dashboard, and settings pages. Each participant evaluates 10 requests sampled from this pool. The sampled requests are presented with outputs from both systems for the same user request.

\paragraph{Interface and Procedure}
For each comparison, the study interface displays the prompt "Which better fits the task?" together with two generated UIs. The outputs are anonymized and randomly assigned to the left or right side. Participants select the more appropriate UI or choose a tie. They may optionally provide a short rationale for their decision. Figure~\ref{fig:arena} shows the user study interface.

\section{Matched structure ablation}\label{app:structure_ablation}
To isolate the contribution of deterministic ontology-derived structure from retrieval and constrained filling, we additionally compare OGen with a flat composed condition over byte-identical retrieved component sets and with a topology-preserving control whose component identities are shuffled.
We run all $38$ tasks with Qwen3-0.6B over five paired seeds, yielding $190$ task--seed observations per condition.
OGen obtains executable and fulfillment means of $0.953$ and $0.817$, compared with $0.832$ and $0.636$ for flat composition and $1.000$ and $0.120$ for the shuffled control.
Against flat composition, the task-clustered paired differences are $+0.121$ for executable (95\% bootstrap CI $[+0.026,+0.216]$, sign test $p=0.0074$) and $+0.180$ for fulfillment (95\% CI $[+0.077,+0.296]$, $p=0.0072$).
The gain is clear on the $32$ in-catalog tasks, whereas the six out-of-catalog tasks are inconclusive.
A separate single-concurrency run over all $38$ tasks records a median latency of $1.36$~s for OGen and $3.38$~s for flat composition; because this timing experiment uses one seed on a local server, we treat it as descriptive rather than inferential.

\section{Cross-design-system and cross-framework checks}\label{app:ds_framework_checks}
We repeat the matched planner-versus-composed comparison on the $26$ tasks supported by a separately authored $61$-component design system in the same Svelte runtime.
The fulfillment difference remains positive at $+0.054$, but its task-clustered 95\% bootstrap interval includes zero ($[-0.006,+0.110]$), while the executable difference is $-0.046$ ($[-0.223,+0.139]$).
This independently authored check is therefore inconclusive.
We then evaluate the React/MUI integration over all $38$ tasks and five paired seeds, with identical allowed sets for all $190$ planner--composed pairs.
Across all tasks, OGen obtains executable and fulfillment means of $0.926$ and $0.815$, versus $0.289$ and $0.077$ for flat composition; the task-clustered differences are $+0.637$ (95\% CI $[+0.479,+0.774]$) and $+0.738$ ($[+0.614,+0.845]$), respectively.
On the $29$ tasks fully supported by the MUI ontology, the corresponding differences are $+0.697$ ($[+0.572,+0.814]$) and $+0.815$ ($[+0.706,+0.906]$), with both sign tests below $2.2\times10^{-7}$.
As a real-render sanity check, we persist every generated tree and render it through React and the actual MUI registry: all $190$ OGen trees complete server-side rendering, whereas eight of the $190$ flat-composition trees raise MUI context or topology errors. Registered-only rendering (no unknown or explicit fallback node) succeeds for $176$ OGen trees and $50$ flat-composition trees. None of the OGen trees emits a React warning or raises a rendering exception after internal slot metadata is removed at the runtime boundary and design-system defaults are applied to stateful MUI components. A browser smoke test further loads $12$ representative validated OGen trees spanning dashboards, forms, checkout, explorers, product, profile, and notification screens; all $12$ render without console warnings, errors, or horizontal overflow, and the ten screens exposing an input or button accept the corresponding basic interaction.
The nine out-of-catalog tasks remain inconclusive by sign test, so we treat this result as evidence for portability across the implemented Svelte/Flowbite and React/MUI stacks, rather than unrestricted design-system generality.

\end{document}